\documentclass[11pt]{article}

\usepackage[margin=1.1in]{geometry}
\usepackage{amsmath,amssymb}
\usepackage{microtype}
\usepackage{booktabs}
\usepackage{array}
\usepackage{tabularx}
\usepackage{natbib}
\usepackage[hidelinks]{hyperref}

\title{Semantic Content Difficulty:\\
Ensemble Disagreement in Ontology-Based Text Categorization}

\author{Ariel J. Kamen \and Daniel Kamen \and Yakov Kamen}

\date{August 2026}

\begin{document}
\maketitle

\begin{abstract}
Documents differ in how consistently automated systems map them to a fixed
taxonomy. This paper studies that observable variation. We define Semantic
Content Difficulty (SCD) as the mean pairwise Jaccard distance between the
category sets returned by an ensemble of language models. The score is
bounded and accommodates variable-size multi-label outputs. It is not an
intrinsic property of a document; it is conditional on the taxonomy, prompt,
model ensemble, parsing procedure, and decoding configuration.

We apply SCD to previously generated outputs for 8{,}660 documents, ten
language models, and the 698-category IAB Content Taxonomy 2.2. Raw SCD has
mean 0.503, median 0.518, standard deviation 0.145, and maximum 0.907. The
scores span a broad range, which supports ranking documents by disagreement
but does not establish universal easy and hard cutoffs.

A prior manual review of 361 documents in a high-score tail reported two
sources of disagreement. Approximately 73 percent were coherent documents
with several plausible topics, while approximately 27 percent were
structurally degraded by concatenation, preprocessing artifacts, keyword
dumps, or poor translation. High disagreement can therefore reflect either
semantic breadth or corpus damage. SCD is most useful as a screening variable
used with corpus-quality checks, not as a standalone measure of ambiguity or
correctness.
\end{abstract}

\section{Introduction}

Human readers judge some documents as simple and others as complex; this
paper studies a machine-observable counterpart of that variation.
Documents differ in how readily they map to a fixed taxonomy. A focused
document may elicit nearly identical category sets, whereas a multi-topic
or structurally degraded document may elicit divergent outputs. These
mechanisms are not equivalent, but both can increase observed disagreement.
This paper measures that disagreement when separately queried models map the
same text to the same category inventory. The result is an operational
property of the document, taxonomy, prompt, and ensemble rather than a
universal measure of semantic complexity.

A text classification system can fail for several reasons. The model may
lack relevant knowledge, the prompt may be unclear, the label inventory
may not fit the content, or the content itself may support several
reasonable labels. Aggregate accuracy does not separate these cases. It
also hides variation across individual documents.

If several capable
systems assign substantially different category sets to the same text,
the item is operationally difficult for that ensemble and taxonomy. The
same item may be easy under a different label inventory or a different
set of models. We use the term Semantic Content Difficulty (SCD) for
this conditional disagreement score.

The proposed measure is the mean pairwise Jaccard distance between model
outputs. Jaccard distance is appropriate because taxonomy-based content
classification is commonly multi-label and the number of selected labels
can vary by document and model. The score requires no reference label, probability calibration, or access
to model internals. Jaccard distance itself is standard; the contribution is
its document-level operationalization, the corpus-scale characterization,
and the audit of distinct mechanisms that produce high disagreement.

The empirical analysis uses categorization outputs generated in two
previous studies of ten large language models on 8{,}660 documents
labeled under the IAB Content Taxonomy 2.2
\citep{kamen2025,kamenkamen2025}. The present paper is a secondary
analysis of those outputs. Human reference labels are not used to
compute SCD.

The paper makes three contributions:
\begin{enumerate}
  \item It defines a per-document disagreement measure for variable-size
        multi-label outputs and states its basic properties.
  \item It reports the empirical distribution of the measure on a large
        taxonomy-based categorization corpus.
  \item It shows through a high-score audit that disagreement caused by
        coherent multi-topic content cannot be separated from
        disagreement caused by damaged input using SCD alone.
\end{enumerate}

The claims are deliberately limited. SCD does not establish a unique
correct label, does not measure human disagreement, and does not
identify why models disagree. It ranks items by disagreement under a
fixed experimental configuration.

\section{Related Work}

\subsection{Agreement and label variation}

Inter-annotator agreement has traditionally been used to evaluate the
reliability of labels and annotation procedures
\citep{cohen1960,fleiss1971,krippendorff2004}. Later work showed that
annotator disagreement is often systematic and can reflect legitimate
variation rather than annotation error
\citep{snow2008,passonneau2014,aroyo2015,pavlick2019}. This distinction
is now commonly discussed as human label variation
\citep{umaetal2021,plank2022}. Recent work also separates plausible
label variation from invalid annotations, because the two require
different responses \citep{webergenzel2024}.

SCD follows the same general principle that disagreement can contain
information. Its unit of analysis is different. Agreement coefficients
usually summarize annotator behavior over a dataset, whereas SCD assigns
a disagreement score to each document. We do not apply a chance correction. A chance-corrected coefficient would
require an explicit null model for variable-size sets and highly nonuniform
category frequencies, which is not part of the present measurement. In
addition, the interpreters in this study are language models rather than
human annotators. Model variation should not be assumed to reproduce human
variation.

\subsection{Ensemble disagreement and uncertainty}

Ensemble diversity has long been studied as a factor in predictive
performance \citep{kuncheva2003,kuncheva2004}. In probabilistic machine
learning, disagreement among ensemble members is often used as a signal
of epistemic uncertainty \citep{lakshminarayanan2017}. Most such work
uses disagreement to improve a final prediction or to detect unreliable
predictions. Here, disagreement itself is the document-level quantity of
interest.

Recent work on public-comment analysis also uses multi-model
disagreement to identify inputs that warrant human review
\citep{najera2026}. The present study differs in its use of
variable-size category sets from a large explicit taxonomy and in its
focus on a general, set-based score.

\subsection{Large hierarchical taxonomies}

Hierarchical text classification maps documents to labels connected by
parent--child relations. Large label spaces create sparse and
overlapping semantic regions, which complicate both training and
evaluation \citep{silla2011,kosmopoulos2015}. The IAB Content Taxonomy
2.2 contains 698 categories and is designed for broad web content
\citep{iab2020}. Previous experiments on the corpus used here found
substantial variation among individual language models and improvements
from ensemble aggregation \citep{kamen2025,kamenkamen2025}. SCD reuses
the individual outputs before aggregation.

\section{Definition of Semantic Content Difficulty}

Let $c$ be a document and let $\mathcal{O}$ be a finite taxonomy. An
ensemble contains $n$ interpreters $f_1, \ldots, f_n$. Interpreter
$f_i$ returns a set of categories
\[
S_i(c) \subseteq \mathcal{O}.
\]
The number of selected categories may differ across interpreters.

For two outputs, define Jaccard distance
\begin{equation}
d_{ij}(c) \;=\; 1 - \frac{|S_i(c) \cap S_j(c)|}{|S_i(c) \cup S_j(c)|}.
\label{eq:jaccard}
\end{equation}
If both sets are empty, we define $d_{ij}(c) = 0$. The experiments
analyzed here produced nonempty sets.

Semantic Content Difficulty is the mean distance across all unordered
pairs:
\begin{equation}
\mathrm{SCD}(c;\, \mathcal{O}, \mathcal{F}) \;=\;
\frac{2}{n(n-1)} \sum_{1 \le i < j \le n} d_{ij}(c).
\label{eq:scd}
\end{equation}
The notation includes the taxonomy $\mathcal{O}$ and ensemble
$\mathcal{F}$ to make the conditional nature of the score explicit.

Because each pairwise distance lies in $[0,1]$, SCD also lies in
$[0,1]$. It is zero exactly when all interpreters return the same category
set. Under the nonempty-output condition used in this study, it is one
exactly when the returned sets are pairwise disjoint.

\paragraph{Example.}
Suppose three interpreters return $S_1 = \{a, b, c\}$, $S_2 = \{a\}$,
and $S_3 = \{b\}$. The three pairwise distances are $2/3$, $2/3$, and
$1$, so $\mathrm{SCD} = 7/9$. This score indicates substantial
disagreement, but it does not identify which output is correct.

\paragraph{Interpretation.}
A high score means that the ensemble selects different regions of the
label space. The reason may be semantic breadth, unclear category
boundaries, model error, prompt sensitivity, or poor input quality. A
low score means that the ensemble converges, not that the shared answer
is correct. These distinctions are important when SCD is used in an
operational pipeline.

\section{Data and Methods}

\subsection{Corpus and taxonomy}

The corpus contains 8{,}660 text documents from varied domains. It was
assembled for earlier comparative studies of language-model
categorization \citep{kamen2025,kamenkamen2025}. Each document also has
human reference labels, but those labels are not used in the SCD
calculation.

All model outputs use the IAB Content Taxonomy 2.2, which contains 698
categories arranged in a hierarchy \citep{iab2020}. The analysis uses
the parsed category sets stored by the earlier experimental pipeline.
No voting, thresholding, or reconciliation is applied before computing
pairwise distances.

\subsection{Interpreter ensemble}

The earlier studies report the ten model families shown in
Table~\ref{tab:models}. The archived analysis records preserve these
family-level identifiers, not immutable provider snapshot identifiers.
This limits exact reproduction and is discussed in
Section~\ref{sec:limitations}.

\begin{table}[t]
\centering
\caption{Language-model systems reported in the source experiments.}
\label{tab:models}
\begin{tabular}{cl}
\toprule
System label & Reported model family or variant \\
\midrule
1  & Claude 3.5 \\
2  & Gemini 1.5 Flash \\
3  & Gemini 2.0 Flash Experimental \\
4  & Llama 3.1 8B, 8192-token serving variant \\
5  & Llama 3.3 70B Versatile \\
6  & DeepSeek, version not retained \\
7  & xAI Grok, version not retained \\
8  & Mistral, version not retained \\
9  & GPT-OSS-20B \\
10 & GPT-OSS-120B \\
\bottomrule
\end{tabular}
\end{table}

The source experiments used the same zero-shot taxonomy constraints for
all systems and asked each system to return applicable IAB categories.
The present study does not make new model calls. It analyzes the stored
sets produced by that process.

\subsection{Analysis}

For each document, we compute all $\binom{10}{2} = 45$ pairwise Jaccard
distances and average them using Eq.~\eqref{eq:scd}. We report the
minimum, maximum, mean, median, standard deviation, and selected
percentiles across documents.

The original analysis also used a corpus-normalized score obtained by
dividing raw SCD by the observed maximum, $0.907$. We do not use that
normalization for general interpretation because it changes when the
corpus or ensemble changes. It is used only to reproduce the previously
selected high-score audit set. A normalized cutoff of $0.80$
corresponds to raw SCD greater than approximately $0.726$ and selects
361 documents. The cutoff is operational, not a natural boundary in the
distribution.

The prior analysis reports manual inspection of all 361 documents in this
tail using two broad dispositions: coherent content containing several
plausible topics, and structurally degraded content whose text was not a
reliable semantic unit. Degraded content included concatenated unrelated
passages, aggressive NLP preprocessing artifacts, keyword or navigation
dumps, and poor machine translation. The retained review summary does not
document reviewer count, repeated ratings, or inter-reviewer agreement.
Accordingly, the audit is treated as exploratory.

\section{Results}

\subsection{Distribution of SCD}

Table~\ref{tab:distribution} summarizes raw SCD across the 8{,}660
documents. The mean and median are close, and the middle 80 percent spans a
wide range from $0.318$ to $0.686$. These summary statistics do not establish
natural cutoffs between discrete difficulty groups. We therefore treat SCD
as a continuous ranking variable rather than a universal tier system.

\begin{table}[t]
\centering
\caption{Distribution of raw SCD across 8{,}660 documents.}
\label{tab:distribution}
\begin{tabular}{lc}
\toprule
Statistic & SCD \\
\midrule
Minimum            & 0.000 \\
10th percentile    & 0.318 \\
Mean               & 0.503 \\
Median             & 0.518 \\
Standard deviation & 0.145 \\
90th percentile    & 0.686 \\
Maximum            & 0.907 \\
\bottomrule
\end{tabular}
\end{table}

The maximum below $1.0$ means that no document produced category sets
that were disjoint for every model pair. This fact is descriptive. It
does not by itself establish a competence scale for the ensemble,
because the maximum also depends on output-set size, prompt constraints,
category frequency, and correlation among models.

\subsection{High-score audit}
\label{sec:audit}

Table~\ref{tab:audit} reports the exploratory audit of the 361
documents with raw SCD above approximately $0.726$. The review assigned documents in the same score range to two broad
groups.

\begin{table}[t]
\centering
\caption{Exploratory audit of the high-score tail ($N = 361$); reported shares are approximate.}
\label{tab:audit}
\small
\begin{tabularx}{\textwidth}{p{4.0cm}cX}
\toprule
Group & Share & Operational description \\
\midrule
Coherent multi-topic content & 73\% & Readable documents containing
several legitimate topical signals. Examples included historical
narratives, cultural articles, multi-item roundups, and horoscopes that
covered many life domains. \\
\addlinespace
Structurally degraded content & 27\% & Inputs damaged by concatenation,
preprocessing, scraping, keyword accumulation, or poor translation. The
text did not behave as one coherent semantic unit. \\
\bottomrule
\end{tabularx}
\end{table}

A historical narrative about the fall of Golconda illustrates the first
group. It combined military history, performing arts, patronage,
politics, and urban change. Different category sets were reasonable
because the document genuinely crossed several parts of the taxonomy. A
daily horoscope covering all twelve signs had a similar score for a
different reason: it intentionally combined finance, health,
relationships, work, and family in one document.

The degraded group produced high disagreement without comparable
semantic richness. When unrelated fragments were joined, different
models emphasized different fragments. When text was reduced to stems,
product terms, or navigation labels, models had little coherent context
from which to select categories. Both mechanisms raise SCD, but they
call for different actions.

\section{Discussion}

\subsection{Appropriate uses}

SCD is useful when the goal is to rank documents by model disagreement
under a fixed taxonomy. It can support sampling for error analysis,
prioritization for human review, and comparison of model behavior
across subsets of a corpus. Because the score is calculated from sets,
it is also easy to audit: each value can be traced to explicit overlaps
and differences among model outputs.

The high-score audit shows that SCD should be paired with a
text-quality or coherence check. Without that second signal, a review
queue will mix genuinely multi-topic documents with broken inputs. In a
production pipeline, degraded items should be routed to corpus
maintenance, while coherent high-disagreement items may require
multi-label handling, document splitting, or human judgment.

The IAB setting suggests one domain-specific application. In contextual
advertising, SCD could be evaluated as a triage signal for pages whose
category assignments are unstable across models. Such pages may require
broader labels, additional quality checks, or manual review before they are
used for targeting. This study does not evaluate campaign outcomes, placement
rules, or exclusion policies, so those uses remain hypotheses rather than
empirical findings.

Aggregating SCD by taxonomy category may also reveal areas where
category boundaries deserve inspection. Such an analysis would be
diagnostic, not causal. High average disagreement for a category could
reflect ontology design, document composition, model training, or
unequal sample sizes.

\subsection{What SCD does not measure}

SCD does not measure correctness. Ten models can agree on the same
wrong answer. It also does not directly measure ambiguity in human
judgment. Language models are trained on overlapping data, belong to
related families, and follow similar alignment practices, so their
disagreements are not independent samples from a human population.
Human annotation is required before making claims about human
interpretive variation.

SCD is also not invariant across experiments. Changing the prompt,
allowed number of labels, taxonomy version, decoding settings, or model
ensemble can change both the score scale and the ranking of documents.
Cross-corpus comparison is meaningful only when these conditions are
held fixed or explicitly calibrated.

\section{Limitations}
\label{sec:limitations}

First, the study is a secondary analysis of one corpus and one
taxonomy. The empirical distribution should not be treated as
universal.

Second, the ensemble includes related model families. Correlated
systems reduce the effective diversity of the ensemble and can lower
measured disagreement. The ten systems also represent a particular
period in model development.

Third, the archived records preserve model-family names but not all
provider snapshot identifiers, access dates, and decoding parameters.
This weakens exact reproducibility. Future data collection should store
immutable model identifiers, full prompts, parsing code, temperatures,
seeds when available, and repeated runs for a stability analysis.

Fourth, the high-score audit did not record an independent agreement
coefficient for the manual review. Its 73 percent and 27 percent split
is therefore descriptive and should be replicated with a documented
review protocol.

Finally, the source documents include third-party text, which constrains
public release of the full corpus. Reproducible future work should use a
corpus that can be distributed with model outputs, audit labels, prompts,
and analysis code.

The most important validation steps are to test rank stability across prompt
variants and model subsamples, compare SCD with human disagreement, and
measure its relationship to per-document classification error. Those analyses
would determine whether SCD is useful beyond the specific configuration
studied here.

\section{Conclusion}

Semantic Content Difficulty is a simple per-document measure of
ensemble disagreement for ontology-based multi-label classification. On
8{,}660 documents and ten language models, the score spanned a broad range, and the available summary statistics did
not establish natural easy and hard groups. A
review of the high-score tail found that the same disagreement level
can arise from coherent multi-topic content or from damaged input.

The practical conclusion is limited but useful. SCD can rank items for
inspection, but it should not be interpreted as an intrinsic property
of content, a correctness score, or a direct measure of human
ambiguity. It is most informative when the taxonomy, prompt, and
ensemble are fixed and when corpus-quality checks are applied alongside
it.

\section*{Data and Code Availability}

This paper analyzes model outputs generated in prior work. The authors can
provide derived output tables and analysis code where redistribution terms
permit. Release of the underlying source text is subject to the licensing and
redistribution terms of the original corpus.

\section*{Use of Generative Language Tools}

A generative language model was used for editorial assistance. The authors
reviewed the manuscript and take responsibility for its analysis, claims, and
references.

\end{document}